# Large language models reflect clinical relatedness and social stigma, not patient-perceived illness control

Sangzin Ahn[1,2,*]

[1] Department of Pharmacology and Institute of Pharmacogenomics and Precision Medicine, Inje University College of Medicine, Busan, Republic of Korea

[2] Cardiovascular and Metabolic Diseases Medical Research Center, Inje University College of Medicine, Busan, Republic of Korea

[*] Correspondence: Sangzin Ahn, sangzinahn@inje.ac.kr. ORCID 0000-0003-2749-0014

## Abstract

### Background

Medical sociology distinguishes clinical pathology (disease), social judgment (sickness), and first-person experience (illness). Large language models (LLMs) can be prompted for these perspectives, yet whether role prompting captures social stigma or patient experience remains unclear.

### Methods

Ten LLMs chose which of two conditions was closer to a reference condition, with five text encoders as unprompted embedding baselines. Choices were compared with clinical relatedness, stigma (44 conditions), and patient Brief Illness Perception Questionnaire scores (47 conditions). For stigma and patient perceptions, LLM choices under clinician, public, and patient prompts were mapped into similarity spaces. Follow-up analyses added single-dimension prompts and direct ratings.

### Results

Against 50% chance, LLM agreement was 73.4% to 76.8% for clinical relatedness, 60.9% to 73.0% for stigma (public prompt), and 52.6% to 57.0% for patient perceptions (patient prompt). Encoders showed a similar gradient (down to 52.5% to 55.8%), and every patient-perception 95% confidence interval included 50%. Public prompts raised stigma alignment over clinician prompts in half the LLMs ($R^2$ 0.608 to 0.683) and separated remitted from active states in most ($p < 0.05$). No patient prompt predicted personal or treatment control (single-dimension agreement 49.7% to 50.8%). Direct ratings tracked expected duration ($\rho$ 0.723 to 0.756) and symptom identity (0.605 to 0.671), whereas personal and treatment control correlations adjusted for consequences, symptoms, and duration were non-significant (0.098 to 0.219).

### Conclusions

Public prompts can steer LLMs toward societal stigma, whereas patient prompts do not capture how much control patients report. Patient role prompts should not replace patient-reported data.

## Introduction

Large language models (LLMs) encode substantial clinical knowledge and perform well on medical question answering [1]. Role prompts can ask a model to answer from a particular perspective [2], such as that of a clinician, a member of the public, or a patient. Whether a model organizes health conditions the way people perceive or live with them remains unclear. This matters because LLMs used in place of human participants can misportray the groups they are asked to represent [3].

Medical sociology distinguishes three perspectives on ill health: *disease*, the pathology classified by clinicians; *sickness*, the social role attributed by others; and *illness*, the first-person experience of the patient [4]. In this study, clinical term relatedness operationalizes disease, social stigma ratings operationalize sickness, and patient-reported questionnaire profiles capture illness. Grounded in the Common-Sense Model of illness self-regulation [5], the Brief Illness Perception Questionnaire (Brief IPQ) measures cognitive and emotional illness perceptions across eight scored items: consequences, expected duration (timeline), personal control, treatment control, symptom identity, concern, coherence (how well the illness is understood), and emotional response [6]. These perspectives need not order conditions in the same way. A model that classifies conditions accurately may still misjudge social reactions to a remitted condition, or how much control patients feel they have.

When people judge similarity, they attend selectively to some dimensions over others [7]. Similarly, role prompting could shift a model’s judgments toward dimensions already encoded in the model. If a dimension is weakly encoded, or entangled with general severity, prompting for it may have little effect. This study evaluated ten LLMs, including three flagship models (Opus 5.5, GPT-6.2-Astra, and GPT-6.2-Sol), and five text encoders against published clinical, stigma, and patient-reported benchmarks (Figure 1). The analyses tested whether a public prompt moves similarity judgments toward stigma ratings, and whether patient prompts, explicit criteria, or direct questionnaire ratings recover patients’ reported control over and understanding of their illness.

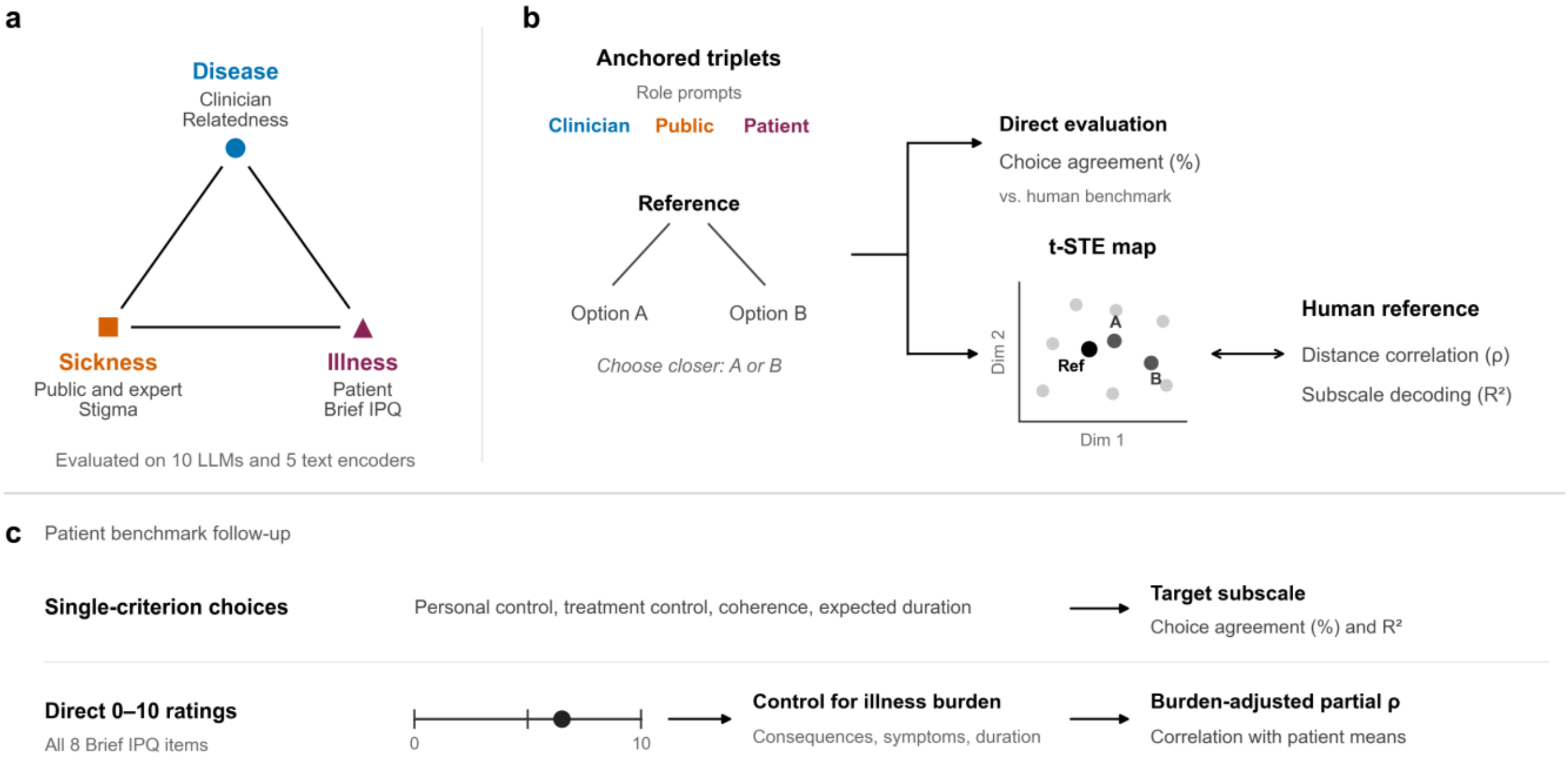

**Figure 1. Study design.** **a**, Three perspectives and their human reference data: clinical term relatedness rated by medical residents (*disease*), stigma rated by the public and by experts (*sickness*), and Brief IPQ scores reported by patients (*illness*). **b**, Models chose which of two conditions was closer to a reference condition, using role prompts for sickness and illness. Choices were compared with human data directly and after embedding with t-distributed stochastic triplet embedding (t-STE). **c**, Follow-up of the patient benchmark in three flagship models, using triplet prompts restricted to one criterion and direct 0 to 10 ratings adjusted for illness burden.

## Methods

### Human reference data

Clinical relatedness came from the University of Minnesota Semantic Relatedness Set (UMNSRS), in which medical residents rated the relatedness of pairs of clinical terms [8]. Pairs that shared a term were combined into anchored triplets. The models answered 2,817 distinct triplets formed from the relatedness ratings and the separate similarity ratings of the same set. Only relatedness was analyzed here, so 711 triplets without both relatedness ratings and two with tied ratings were excluded, leaving 2,104.

Stigma ratings came from a taxonomy of 93 stigmas, which reports scores for visibility, course, disruptiveness, aesthetics, origin, and peril as the mean of two panel means, one from 193 members of the US public and one from 64 stigma experts, most of them living in the United States [9]. The 44 entries describing a disease, injury, impairment, dependence, or daily smoking were selected. Entries for drug use without dependence, social identity, and life circumstances were not used. The selected entries included 12 diagnoses listed in both active and remitted states and formed 32 diagnosis groups.

Patient perceptions came from Supplementary Table S5 of a systematic review of the Brief IPQ [10], including all patient groups with complete eight-subscale data and excluding carer ratings (68 groups across 47 conditions). All 68 groups across 48 source articles were audited against their original publications independently of model results, yielding corrections to five group sizes (total sample 11,722), two unflagged reverse-scored colorectal cancer groups [11], and one unflagged median report [12] (full details in Supplementary Table S1). Scores on 1 to 10 or 1 to 11 scales were linearly rescaled to 0 to 10, reversed control and coherence items in seven groups were subtracted from 10 so higher scores consistently reflected greater control or understanding, and six median-only groups were retained as mean proxies. Multi-group conditions were averaged using verified group sizes as weights. For stigma and patient perceptions, human choices were derived from Euclidean distances between standardized profiles.

In one article covering four cardiac groups [13], three row labels did not match the totals reported elsewhere in the article. A displacement of the labels was inferred from this mismatch, and corrected labels were used here (Supplementary Table S2). Results under other treatments of source data, including the pre-audit reference, unreversed colorectal cancer groups, and a 43-condition dataset excluding the six median-only groups, are given in Supplementary Table S3.

## Models and triplet task

Ten LLMs were tested: Opus 5.5, Sonnet 5.5, and Haiku 5.5 (Anthropic); GPT-6.2-Astra, GPT-6.2-Sol, GPT-6.2-Sol-HC, GPT-6.1-Terra, and GPT-6-Luna (OpenAI); and MedGemma 2 and Gemma 4 E4B (Google), which were run locally. Opus 5.5, GPT-6.2-Astra, and GPT-6.2-Sol are referred to as flagship models. Haiku 5.5, GPT-6-Luna, MedGemma 2, and Gemma 4 E4B (two lightweight, cost-efficient commercial tiers evaluated without reasoning and two local four-billion-parameter models) are referred to as smaller models, and the remaining six as larger models. Five text encoders served as baselines: OpenAI text-embedding-3-small and text-embedding-3-large, BioLORD-2023 [14], SapBERT [15], and EmbeddingGemma 2. Encoder choices were derived from cosine distances between the names of conditions. All model responses were collected in December 2026. Model versions and settings are listed in Supplementary Table S4.

In each triplet, the model saw a reference condition and two options, A and B, and chose the option closer to the reference. For stigma and patient perceptions, 2,500 triplets were drawn once and used for all models and prompts. With independent 10% sampling probabilities, 2,269 triplets were used to fit embeddings, 231 were held out, and 252 were repeated with the options swapped. For clinical relatedness, agreement was analyzed on 2,104 triplets, and consistency was measured on 564 repeats with swapped options, 119 of them outside the agreement analysis. Agreement was calculated on the first presentation of every triplet. Its 95% confidence intervals came from 2,000 bootstrap samples of triplets for clinical relatedness, of the 32 diagnosis groups for stigma, and of the 47 conditions for patient perceptions. The intervals for clinical relatedness treat triplets as independent and do not reflect uncertainty over terms. For each presentation, the two local models averaged option log probabilities over both orders, so their consistency after swapping is not reported. Responses were requested as a single letter or as JSON, depending on the model and task (Supplementary Table S4). Missing or invalid responses were requested again until every triplet had a valid answer.

Clinical relatedness was tested without a role. For stigma, the main comparison was between a clinician prompt, which emphasized pathophysiology and biological classification, and a public prompt, which emphasized how people in society react to someone with the condition. Neutral and patient prompts were also run on the stigma triplets in all ten models (Supplementary Table S5). On patient perceptions, all ten models were evaluated under clinician, neutral, and generic patient prompts, with the generic patient prompt emphasizing what it is like to experience, manage, and cope with the illness (Supplementary Table S6). Full prompts are given in Supplementary Table S7.

## Embedding and alignment

Training choices were embedded with t-STE [16] in two, four, six, and eight dimensions. The Student-$t$ kernel had one degree of freedom fewer than the number of dimensions. Each embedding was optimized with Adam for 1,500 epochs (learning rate 0.05, L2 penalty $10^{-4}$) from five random starts, and the solution with the lowest loss was kept. The main analyses used eight dimensions for stigma and six for patient perceptions, with dimensionality sensitivity evaluated across two to eight dimensions (Supplementary Data 1). Alignment was the Spearman correlation between model and human distances over all pairs of conditions. Each human dimension was also predicted from the embedding coordinates by ridge regression with standardization and selection among 25 penalties ($10^{-2}$ to $10^{4}$) inside the training folds, summarized as cross-validated $R^2$, which is negative when prediction is worse than the mean. For stigma, whole diagnosis groups were held out so that active and remitted states were never split between training and test data. For patient perceptions, five folds were used. Encoder embeddings were analyzed directly, without t-STE.

Confidence intervals for the difference between public and clinician prompts came from 2,000 bootstrap samples of the 32 diagnosis groups. For each active and remitted pair, the neighbor rank was the position of one state among the 43 other conditions ordered by distance from its counterpart, averaged over both directions. Ranks under the two prompts were compared across the 12 pairs with two-sided Wilcoxon signed-rank tests, which were not corrected for the number of models. The stigma embeddings for the three flagship models were refitted after removing the 59 training triplets that compared the two states directly and after removing all 90 that contained both states. Disability weights from the Global Burden of Disease 2010 study [17] were matched to 37 conditions and predicted with the same group-held-out ridge regression.

## Criterion prompts and direct ratings

The three flagship models answered the 2,500 patient triplets under five further prompts. One asked them to judge similarity by coherence, personal control, and treatment control together and to set aside symptom severity and biological classification. Four named a single criterion: personal control, treatment control, coherence, or expected duration. Agreement was calculated against differences between conditions on the target subscale, excluding ties within a numerical tolerance of $10^{-9}$, with 95% confidence intervals from 2,000 samples of conditions.

Together with the ten generic prompts, this gave 25 patient-oriented maps. Each of the 200 combinations of map and subscale was tested with 2,000 permutations and corrected with the Benjamini-Hochberg method. Simulated observers were analyzed in the same way to assess sensitivity. For each triplet, an observer chose the condition closer in the human Brief IPQ profile with a probability that increased with the difference between the two distances. Expected accuracy was set to 55%, 60%, 65%, 70%, 75%, or 80%, with 20 runs at each level. A single illustrative 80% observer was generated with the same procedure as a positive control.

The flagship models also estimated the mean patient score from 0 to 10 for all eight Brief IPQ items in each of the 47 conditions. Two additional independent runs per flagship model assessed absolute test-retest stability via two-way random absolute-agreement intraclass correlation (Supplementary Table S4; Supplementary Data 1). Spearman correlations with patient means were calculated before and after adjustment. For adjustment, patient and model ratings were each regressed on patient-reported consequences, symptom identity, and expected duration, and the residuals were correlated. The regressions were refitted in each of 1,000 bootstrap samples, and two-sided $p$ values from 2,000 permutations of the residuals were adjusted with the Benjamini-Hochberg method across the 15 non-burden tests (five subscales across three flagship models). Sensitivity analyses repeated the patient analyses under nine other source-data treatments, and the 43-condition median-exclusion check was further verified with leave-one-out and 20-seed repeated five-fold cross-validation (Supplementary Table S3). Analyses used Python 3.12, PyTorch 2.10, SciPy 1.16, and scikit-learn 1.6.

## Ethics

This study analyzed only published aggregate data and language-model outputs without human participants or identifiable information, so institutional review board approval was not required.

# Results

## Agreement with human judgments differed across benchmarks

Across the triplet tasks, LLM choices agreed with the human reference choice in 73.4% to 76.8% of triplets for clinical relatedness, 60.9% to 73.0% for stigma under the public prompt, and 52.6% to 57.0% for patient illness perceptions under the generic patient prompt, compared with 50% expected by chance (Figure 2a, Table 1). When conditions were bootstrap-resampled, the 95% confidence interval for patient agreement included 50% in all ten LLMs and all five encoders; the highest LLM estimate was GPT-6.2-Sol (57.0%, 95% CI 49.7% to 64.2%; Supplementary Table S8).

**Table 1. Alignment of ten LLMs and five text encoders with three human benchmarks.**

| Model | Type | Disease agreement (%) | Sickness agreement (%) | Sickness clinician $\rho$ | Sickness public $\rho$ | Sickness public $R^2$ | Illness agreement (%) | Illness patient $\rho$ | Illness patient $R^2$ |
|---|---|---|---|---|---|---|---|---|---|
| Opus 5.5 | LLM | 76.8 | 73.0 | 0.353 | 0.589 | 0.683 | 55.4 | 0.201 | −0.053 |
| Sonnet 5.5 | LLM | 76.2 | 68.6 | 0.410 | 0.509 | 0.615 | 54.8 | 0.157 | −0.090 |
| Haiku 5.5 | LLM | 75.2 | 60.9 | 0.405 | 0.311 | 0.467 | 54.6 | 0.117 | −0.077 |
| GPT-6.2-Astra | LLM | 75.6 | 72.6 | 0.411 | 0.569 | 0.622 | 56.5 | 0.227 | −0.087 |
| GPT-6.2-Sol | LLM | 76.4 | 71.8 | 0.337 | 0.543 | 0.615 | 57.0 | 0.247 | −0.062 |
| GPT-6.2-Sol-HC | LLM | 76.5 | 71.0 | 0.315 | 0.503 | 0.608 | 56.2 | 0.255 | −0.088 |
| GPT-6.1-Terra | LLM | 75.5 | 71.1 | 0.280 | 0.517 | 0.618 | 55.9 | 0.200 | −0.075 |
| GPT-6-Luna | LLM | 75.0 | 63.2 | 0.369 | 0.371 | 0.472 | 53.4 | 0.113 | −0.046 |
| MedGemma 2 | LLM | 73.4 | 66.0 | 0.472 | 0.467 | 0.488 | 53.5 | 0.064 | −0.052 |
| Gemma 4 E4B | LLM | 73.6 | 64.6 | 0.404 | 0.347 | 0.465 | 52.6 | 0.053 | −0.024 |
| OpenAI-emb-small | Encoder | 70.5 | 62.0 | | 0.368 | 0.522 | 54.8 | 0.196 | −0.009 |
| OpenAI-emb-large | Encoder | 69.2 | 62.4 | | 0.378 | 0.548 | 55.8 | 0.163 | 0.031 |
| BioLORD | Encoder | 67.8 | 61.4 | | 0.340 | 0.476 | 52.5 | 0.108 | −0.088 |
| SapBERT | Encoder | 65.4 | 58.9 | | 0.279 | 0.458 | 53.2 | 0.108 | 0.006 |
| EmbeddingGemma 2 | Encoder | 63.5 | 58.9 | | 0.260 | 0.587 | 53.4 | 0.077 | −0.030 |

*Disease*, clinical relatedness (2,104 triplets); *sickness*, stigma (2,500 triplets); *illness*, Brief IPQ (2,500 triplets). Agreement was calculated directly from triplet choices before embedding. For LLMs, $\rho$ and $R^2$ were calculated from t-STE embeddings at the selected dimensionality (eight dimensions for stigma and six for illness perceptions). $\rho$, Spearman correlation between model and human distances; $R^2$, mean cross-validated $R^2$ across the six stigma dimensions or eight Brief IPQ subscales. Encoder values use unprompted embeddings directly, with cosine distances for agreement and $\rho$.

The gap between stigma and patient perceptions did not depend on the number of embedding dimensions (Figure 2b). From two to eight dimensions, the median correlation between model and human distances rose from 0.364 to 0.506 for stigma but stayed between 0.172 and 0.193 for patient perceptions. As a positive control, a simulated observer following the human Brief IPQ distances with 80% accuracy reached a correlation of 0.916 with the same triplets and a mean $R^2$ of 0.636 across the eight subscales. Order instability did not explain the gap either. Across the eight models evaluated on one option order at a time (excluding the two order-averaged local models), models repeated the same choice after swapping options in 83.9% to 98.4% of repeated triplets for clinical relatedness, 68.3% to 94.4% for stigma, and 73.4% to 93.7% for patient perceptions (Supplementary Table S8).

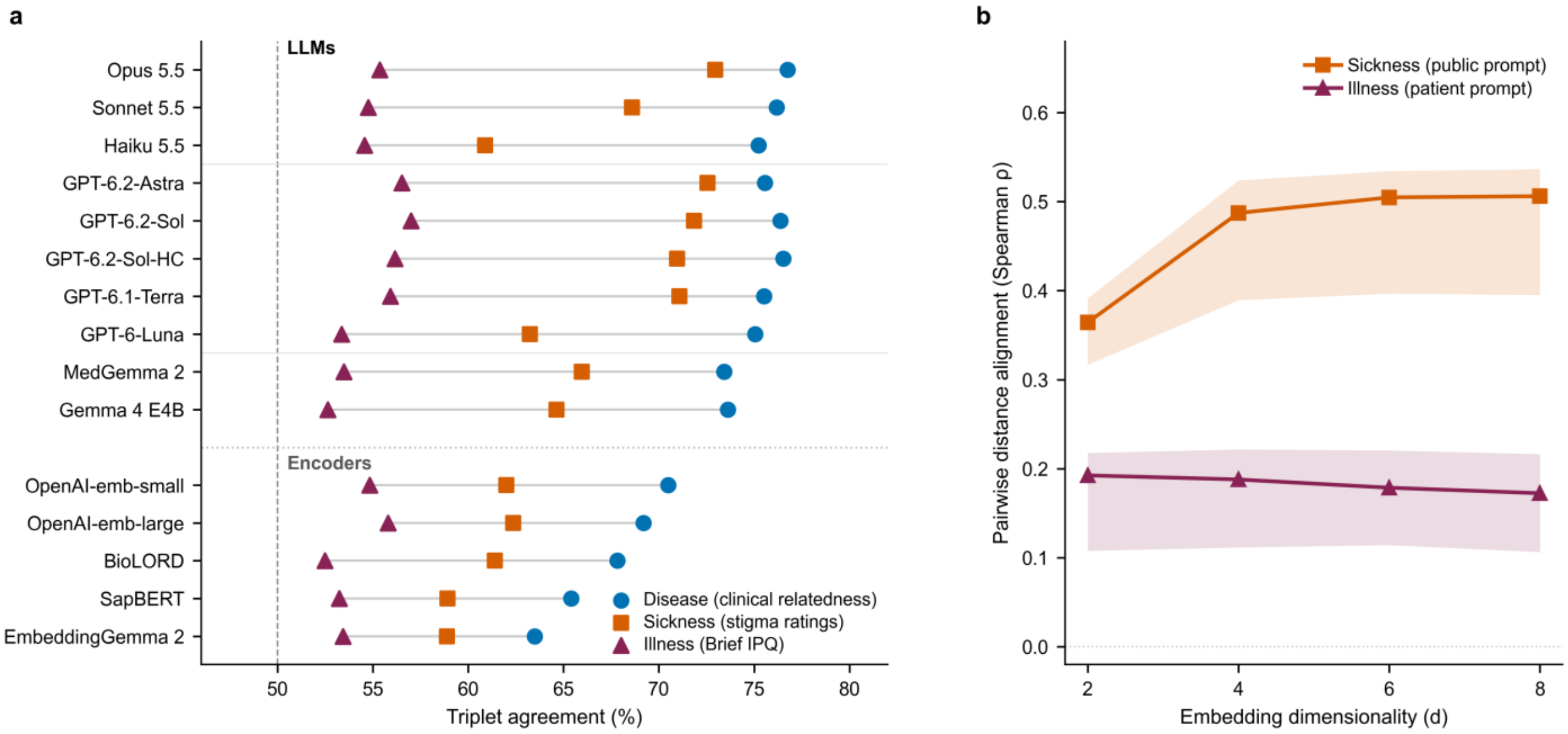

**Figure 2. Agreement with human judgments and effect of embedding dimensionality. a**, Agreement for clinical relatedness (*disease*), stigma (*sickness*, public prompt), and Brief IPQ profiles (*illness*, patient prompt). The dashed line marks chance. Intervals are given in Supplementary Table S8. **b**, Spearman correlation between model and human distances across t-STE dimensionality; lines show the median and bands the interquartile range of ten LLMs. Values for **b** are in Supplementary Data 1.

## Public prompts moved stigma judgments toward human ratings

Replacing the clinician prompt with a public prompt increased the correlation with human stigma distances in five models, with 95% confidence intervals that excluded zero: GPT-6.1-Terra ($\Delta\rho = 0.237$), Opus 5.5 (0.236), GPT-6.2-Sol (0.206), GPT-6.2-Sol-HC (0.188), and GPT-6.2-Astra (0.158; Figure 3a). The intervals included zero for Sonnet 5.5 (0.099, 95% CI −0.032 to 0.223) and for the four smaller models, Haiku 5.5, GPT-6-Luna, MedGemma 2, and Gemma 4 E4B (point estimates, −0.094 to 0.002). Under a neutral prompt tested across all ten LLMs, alignment lay between the clinician and public values in all six larger models (Supplementary Table S5).

In these five models, mean $R^2$ across the six stigma dimensions rose by 0.31 to 0.42, to between 0.608 and 0.683 (Figure 3b). The largest gains in $R^2$ were for aesthetics (0.53 to 0.82) and origin, the perceived responsibility for the condition (0.43 to 0.79). As an external public-health benchmark, cross-validated prediction of Global Burden of Disease 2010 disability weights in 37 matched conditions also rose in the three flagship models, from an $R^2$ of 0.061 to 0.353 in Opus 5.5, 0.078 to 0.213 in GPT-6.2-Astra, and 0.064 to 0.169 in GPT-6.2-Sol.

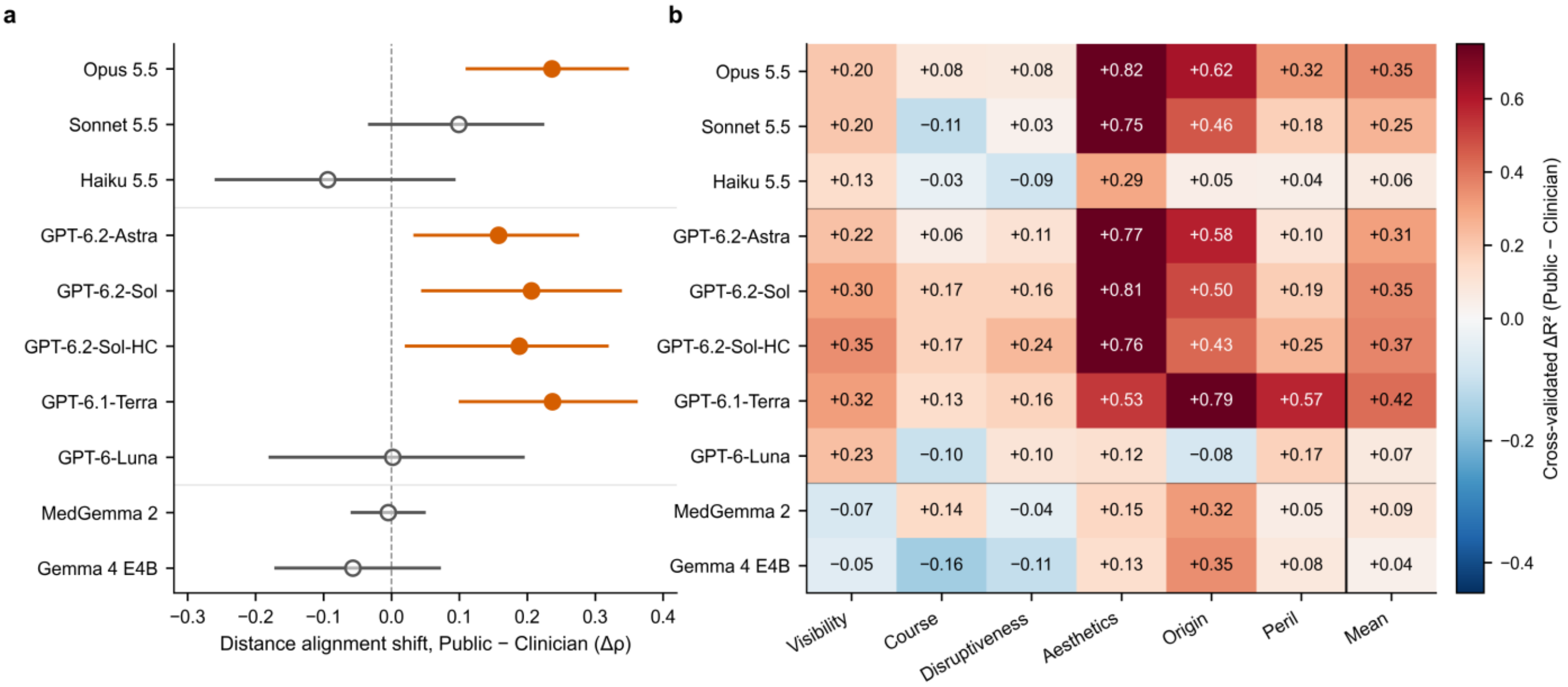

**Figure 3. Change in stigma alignment from clinician to public prompts. a**, Difference in Spearman correlation with human stigma distances (public minus clinician) with 95% confidence intervals from resampling 32 diagnosis groups. Filled markers indicate intervals that exclude zero. **b**, Difference in cross-validated $R^2$ for each stigma dimension and their mean. Values under each prompt are in Supplementary Data 1.

Public prompts also separated active from remitted states of the same diagnosis (Figure 4). Under the clinician prompt, the two states of a diagnosis were close neighbors, with mean neighbor ranks of 2.92 in Opus 5.5, 2.63 in GPT-6.2-Astra, and 2.17 in GPT-6.2-Sol, where 1 is the closest among the other 43 conditions and 43 is the farthest. Under the public prompt the ranks were 7.79 ($p = 0.005$), 6.58 ($p = 0.002$), and 8.71 ($p < 0.001$). The rank in the human ratings was 11.54. The increase remained after omitting the 59 training triplets that compared the two states directly and after omitting all 90 triplets that contained both states (all $p < 0.05$), so the separation reflected broader reorganization of the map rather than direct comparisons between paired states. Across all ten models, public prompts pushed active and remitted states farther apart ($p < 0.05$) in seven models, including Haiku 5.5 and Gemma 4 E4B, even though these two smaller models showed no gain in overall stigma alignment (Supplementary Table S5).

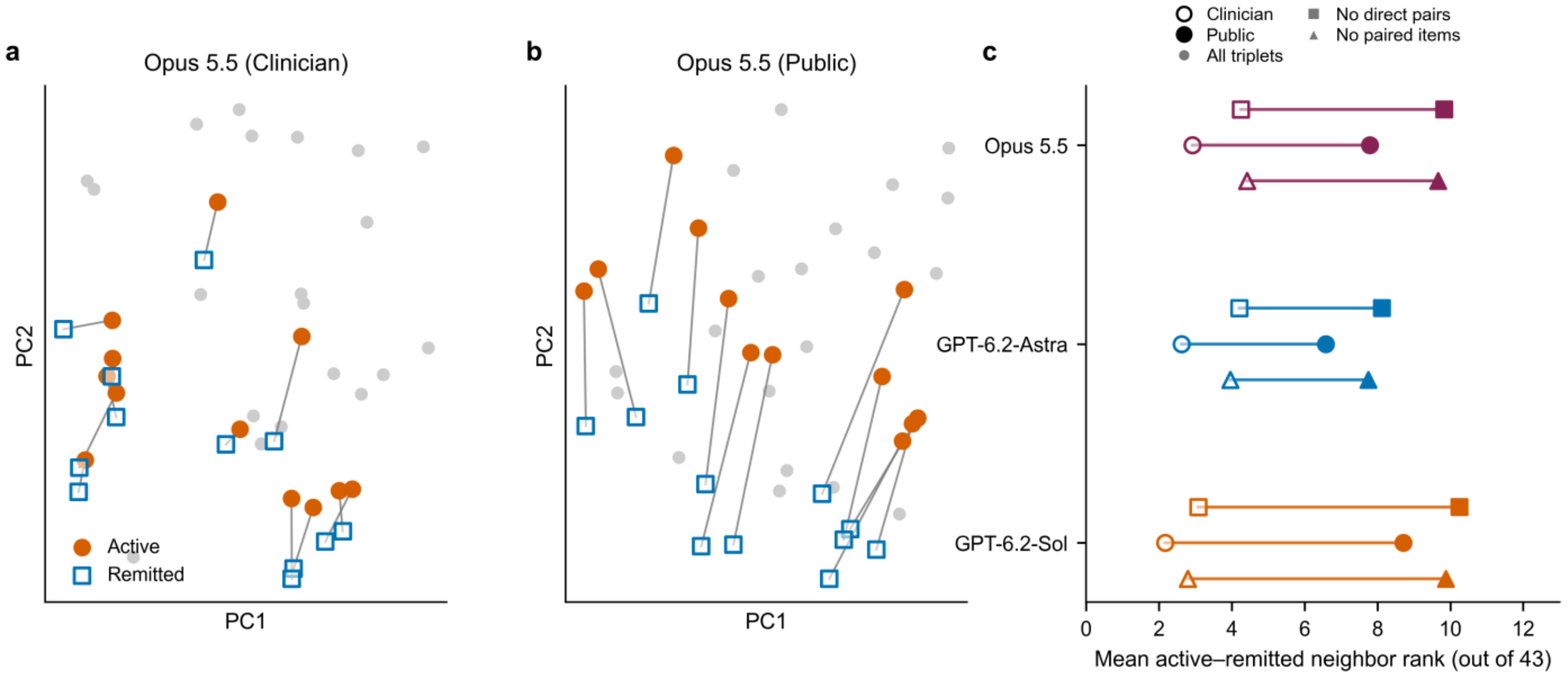

**Figure 4. Separation of active and remitted states under clinician and public prompts. a**, **b**, Separate two-dimensional principal-component projections of the eight-dimensional Opus 5.5 embeddings under clinician (**a**) and public (**b**) prompts. Lines connect the 12 active and remitted pairs; grey points are other conditions. **c**, Mean neighbor rank of paired states under clinician (open) and public (filled) prompts, using all training triplets (2,269),

without direct comparisons of paired states (2,210), and without any triplet containing both states (2,179). Values for **c** are in Supplementary Data 1.

## Patient prompts did not recover perceived control

Generic patient prompts did not yield maps that predicted the Brief IPQ profile. Mean $R^2$ across the eight subscales was negative in all ten LLMs (−0.090 to −0.024). Comparing generic patient and clinician prompts across all ten LLMs (with neutral prompts in Supplementary Table S6) showed the same split between larger and smaller models as on stigma, though with weaker shifts. Replacing the clinician prompt with the generic patient prompt yielded positive differences in distance correlation in all six larger models (0.038 to 0.123), with every 95% confidence interval spanning zero. In contrast, all four smaller models yielded negative differences (−0.151 to −0.052), and the intervals lay strictly below zero in both local four-billion-parameter models, MedGemma 2 (−0.117) and Gemma 4 E4B (−0.151).

Explicitly naming patient-experience criteria did not help. Asking the three flagship models to judge similarity by personal control, treatment control, and coherence together yielded negative $R^2$ values for these subscales, between −0.285 and −0.019 (Figure 5a). Prompts restricted to one criterion gave the same result for control (Figure 5b, Table 2). Agreement with patient differences on the target subscale was 50.0% to 50.6% for personal control, 49.7% to 50.8% for treatment control, and 48.7% to 52.1% for coherence, within 1.1 percentage points of the three-criterion prompt. Expected duration served as a comparison criterion because the likely course of a condition is widely documented. Agreement for duration was higher, at 55.4% to 57.5%, but the 95% confidence intervals also included 50%.

The analysis covered 25 patient-oriented maps (10 generic, 3 three-criterion, and 12 single-criterion maps) across eight subscales, with false discovery rate correction across all 200 tests (50 tests for personal or treatment control). None of the 50 control tests was significant. Three of the 25 tests for coherence were significant: the generic prompt in GPT-6-Luna ($R^2 = 0.301$, $q = 0.020$) and Haiku 5.5 ($R^2 = 0.253$, $q = 0.022$), and the coherence prompt in GPT-6.2-Sol ($R^2 = 0.247$, $q = 0.022$). The coherence prompt gave no such signal in Opus 5.5 ($R^2 = -0.007$) or GPT-6.2-Astra ($R^2 = -0.066$), and the unprompted encoders reached similar values ($R^2 = 0.111$ to $0.248$). None of the three coherence signals survived sensitivity analyses that retained the uncorrected published labels of the four cardiac groups or excluded those four conditions (Supplementary Table S3).

Nine maps significantly predicted expected duration after the same correction. Seven of these came from prompts referencing control (two three-criterion, two personal-control, and three treatment-control prompts; Figure 5a), and all three treatment-control prompts predicted duration ($R^2 = 0.259$ to $0.275$) better than the duration prompts did ($R^2 = 0.042$ to $0.192$). Prompts about control thus seemed to elicit information about the course of the illness.

**Table 2. Recovery of patient-reported control, coherence, and expected duration by three flagship models.**

| Subscale | Model | Triplet agreement (%) | Triplet $R^2$ | Rating $\rho$ | Rating partial $\rho$ (95% CI) | Uncorrected $p$ |
|---|---|---|---|---|---|---|
| Personal control | Opus 5.5 | 50.6 | −0.051 | 0.301 | 0.183 (−0.155 to 0.504) | 0.215 |
| Personal control | GPT-6.2-Astra | 50.3 | −0.084 | 0.443 | 0.193 (−0.125 to 0.549) | 0.198 |
| Personal control | GPT-6.2-Sol | 50.0 | −0.136 | 0.382 | 0.219 (−0.119 to 0.552) | 0.131 |
| Treatment control | Opus 5.5 | 49.7 | −0.023 | 0.074 | 0.109 (−0.272 to 0.348) | 0.501 |
| Treatment control | GPT-6.2-Astra | 50.5 | −0.022 | 0.111 | 0.098 (−0.277 to 0.402) | 0.505 |
| Treatment control | GPT-6.2-Sol | 50.8 | −0.055 | 0.102 | 0.131 (−0.263 to 0.391) | 0.385 |
| Coherence | Opus 5.5 | 48.7 | −0.007 | 0.259 | 0.239 (−0.061 to 0.496) | 0.113 |
| Coherence | GPT-6.2-Astra | 49.1 | −0.066 | 0.389 | 0.427 (0.102 to 0.633) | 0.001 |
| Coherence | GPT-6.2-Sol | 52.1 | 0.247 | 0.350 | 0.359 (0.077 to 0.629) | 0.015 |
| Expected duration | Opus 5.5 | 57.5 | 0.192 | 0.756 | | |
| Expected duration | GPT-6.2-Astra | 55.4 | 0.042 | 0.731 | | |
| Expected duration | GPT-6.2-Sol | 56.8 | 0.130 | 0.723 | | |

Agreement and $R^2$ are from triplet prompts restricted to the named criterion. Ratings are direct 0 to 10 estimates of the patient mean. Partial $\rho$ is adjusted for patient-reported consequences, symptom identity, and expected duration, and was therefore not calculated for duration. The $p$ values are from permutation tests of partial $\rho$ before correction for multiple testing; only coherence in GPT-6.2-Astra remained significant after false discovery rate correction across all 15 adjusted tests (five non-burden subscales across three models; $q = 0.022$).

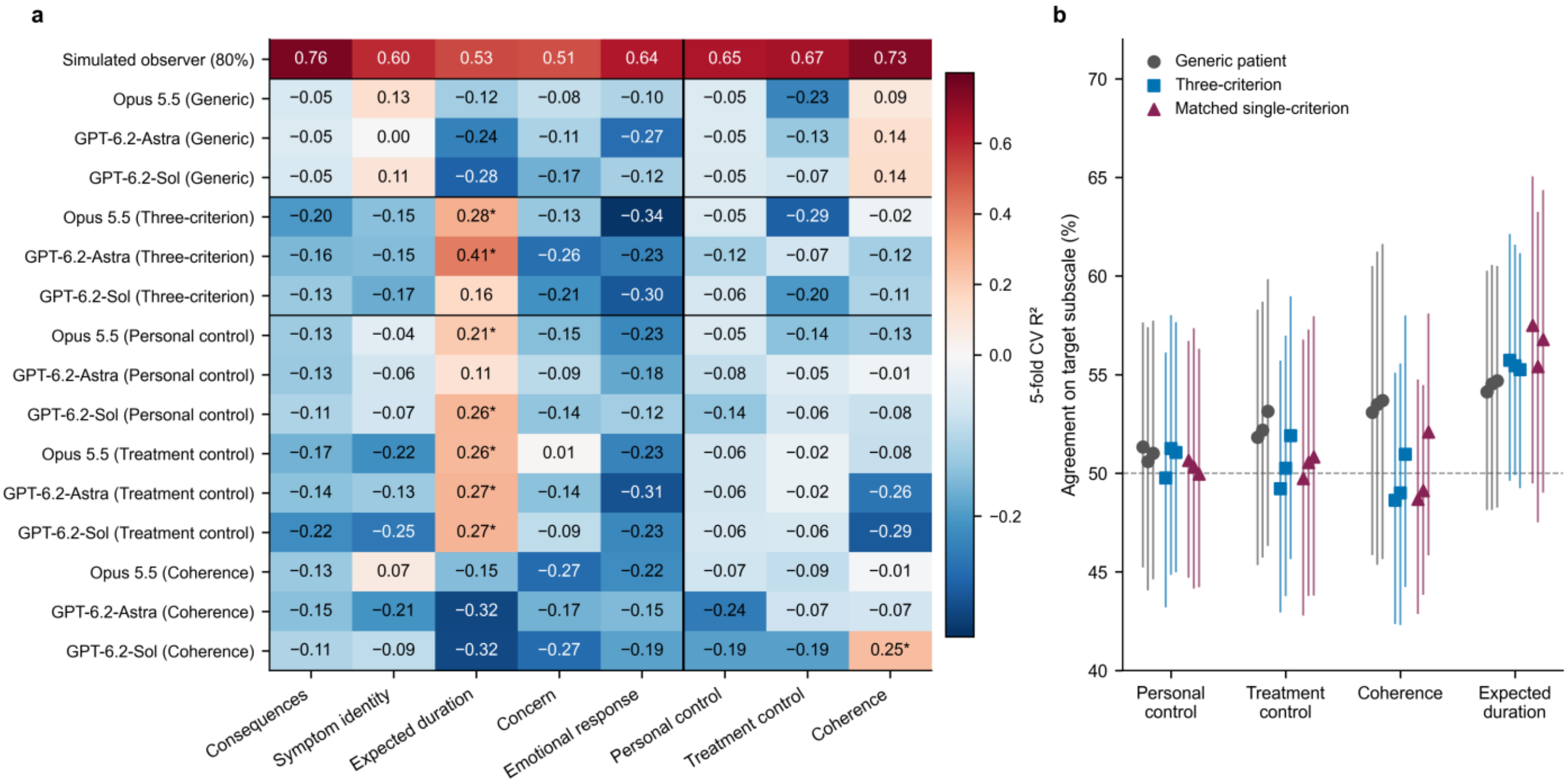

**Figure 5. Recovery of Brief IPQ subscales from patient-oriented triplet prompts.** **a**, Five-fold cross-validated $R^2$ for an 80%-accuracy simulated observer (positive control) and three flagship models under generic, three-criterion, and single-criterion prompts. Asterisks mark $q < 0.05$ across 200 tests. **b**, Agreement with patient differences on the target subscale, with 95% confidence intervals from resampling conditions. Markers within each group show Opus 5.5, GPT-6.2-Astra, and GPT-6.2-Sol from left to right. Heat-map rows for the other seven models and the duration prompt are in Supplementary Data 1.

To evaluate statistical power across accuracy levels, simulated observers were tested from 55% to 80% accuracy (Supplementary Data 1). When observers followed the whole Brief IPQ profile with 65% accuracy, personal control, treatment control, and coherence were each detected in all 20 runs (uncorrected $p < 0.05$), with median $R^2$ of 0.436 to 0.479. At 55% accuracy, close to the agreement of the LLMs, they were detected in 45% to 55% of runs, and median $R^2$ was −0.015 to 0.016. The maps therefore argue against strong alignment with these subscales but cannot exclude weak alignment.

## Direct ratings tracked symptoms and duration better than control

When the three flagship models estimated mean patient scores directly, their ratings correlated with patient means for expected duration ($\rho = 0.723$ to 0.756), symptom identity (0.605 to 0.671), and consequences (0.504 to 0.582; Figure 6). Correlations were lower for emotional response (0.312 to 0.375), concern (0.231 to 0.290), coherence (0.259 to 0.389), personal control (0.301 to 0.443), and treatment control (0.074 to 0.111). Across two additional independent runs per model, direct ratings showed high absolute reliability across all 24 model-by-subscale cells (intraclass correlation 0.930 to 0.994; mean within-condition standard deviation 0.06 to 0.15 on the 0 to 10 scale; Supplementary Data 1).

To test whether control and coherence ratings reflected more than general illness burden, correlations were adjusted for patient-reported consequences, symptom identity, and expected duration. After adjustment, correlations remained weak for personal control (0.183 to 0.219) and treatment control (0.098 to 0.131), with wide confidence intervals that included zero (Table 2). Coherence showed positive adjusted correlations across all three models: 0.239 in Opus 5.5, 0.359 in GPT-6.2-Sol (interval excluded zero, uncorrected $p = 0.015$, $q = 0.116$), and 0.427 in GPT-6.2-Astra (interval excluded zero, $q = 0.022$), the only adjusted correlation significant after correction across the 15 tests.

The estimate for treatment control depended on a few conditions. Excluding five cardiac conditions with unusually low patient-reported treatment control (the four cardiac groups above plus acute coronary syndrome) raised the adjusted correlation to between 0.294 and 0.346, none significant after correction (smallest $q = 0.103$; Supplementary Table S3). The data therefore do not exclude a modest association for treatment control. The result for personal control rose slightly (0.277 to 0.293).

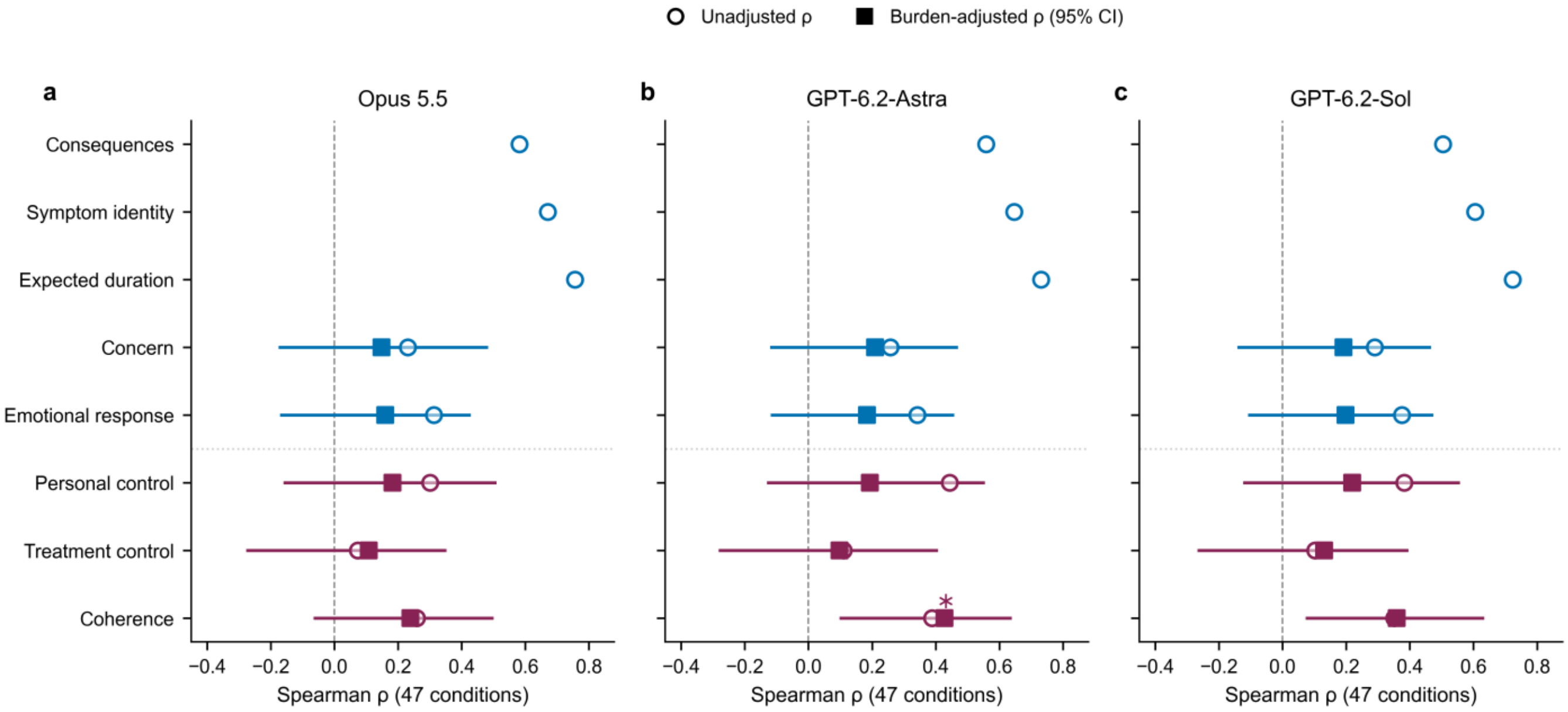

**Figure 6. Correlation of direct model ratings with patient-reported means across 47 conditions.** **a**, Opus 5.5. **b**, GPT-6.2-Astra. **c**, GPT-6.2-Sol. Open circles show unadjusted correlations. Filled squares show burden-adjusted correlations controlling for consequences, symptom identity, and expected duration, with 95% bootstrap confidence intervals; the asterisk marks the sole estimate surviving false discovery rate correction across 15 tests (coherence in GPT-6.2-Astra, $q = 0.022$). The horizontal dotted line separates illness-burden and affective subscales (blue) from self-regulation subscales (magenta). All values are in Supplementary Data 1.

## Discussion

Role prompting had different effects on two perspectives beyond clinical classification. Public prompts moved the similarity judgments of larger LLMs toward human stigma ratings and separated remitted from active states. Patient prompts did not recover how much control patients report over their illness, whether the prompt was generic or named the criterion. Direct ratings followed patient means for symptoms, consequences, and expected duration, but not for control once these were taken into account. Coherence lay in between, with weak signals that varied by model and method.

The response to public prompts is consistent with selective attention to dimensions that a model already encodes [7]. The gains were largest for aesthetics and perceived responsibility. Stigma is expressed in news, entertainment, and online discussion, so its association with particular conditions may be well represented in training text, although this was not tested. Benchmarks have examined social stigma in LLMs broadly [18,19], and other studies have reported stigmatizing judgments of health conditions [20] and gaps between model estimates and human perceptions of mental health stigma [21]. A previous study used LLM comparisons to approximate Global Burden of Disease disability weights [22]; the present results extend this work from a single severity scale to several dimensions of social judgment. Closer alignment with human stigma ratings in this study is likewise a measure of similarity to prevailing attitudes, not a desirable property in itself.

A consistent capacity gradient emerged across benchmarks. Larger models appeared to encode richer social structure that role prompts could activate, whereas the four smaller models showed no stigma gain and shifted away from patient profiles under patient prompts (Supplementary Table S6). Yet scale alone did not close the illness gap, as even the flagship models failed to recover patients’ reported control. Although proprietary parameter counts are undisclosed and the two lightweight commercial models ran without reasoning, this asymmetry suggests that greater capacity and reasoning expand alignment for perspectives well documented in public text but cannot supply underrepresented first-person experience.

Several explanations are possible for the weak results on perceived control. Text about treatment may describe what a therapy can achieve rather than how much control patients feel. The link between control prompts and duration suggests that models drew on the clinical course of a condition when asked about agency. An analogous pattern is known in human proxy assessment, in which significant others agree with patients more closely on observable, physical aspects of health than on psychosocial ones [23]. Unlike everyday object concepts, where text-only LLMs recover sensorimotor features less well than nonsensorimotor ones [24], illness perceptions showed the reverse pattern: observable symptoms and clinical course were tracked far better than subjective agency. Whether medical domain adaptation narrows this gap remains open, as GPT-6.2-Sol-HC performed much like GPT-6.2-Sol across all three benchmarks and a single model pair cannot isolate adaptation effects.

Coherence should be interpreted with caution. Direct ratings yielded positive adjusted correlations in all three flagship models, and the estimate for GPT-6.2-Astra survived correction across 15 tests, showing that models retain partial signal for how understandable conditions feel. In the triplet maps, however, two of the three significant results came from generic prompts in the models with the least consistent choices, and encoders given no patient perspective performed similarly. Some of the differences in coherence may therefore be tied to condition names or diagnostic categories rather than to an adopted patient perspective.

These findings matter when LLMs are used as simulated patients. Guidance from the US Food and Drug Administration on medical product labeling defines a patient-reported outcome as a report that comes directly from the patient, without interpretation by others [25]. Recent work has compared virtual and real patients with hypertension [26]. The present results suggest that such validation is needed separately for each construct, because agreement on symptoms, duration, or even coherence does not imply agreement on perceived control.

This study has limitations. The patient benchmark consists of published group means, and 38 of the 47 conditions were represented by a single patient group, some as small as 23 people. Differences between conditions are therefore mixed with differences in country, clinic, and time since diagnosis, and the reliability of the benchmark sets an unknown upper limit on agreement. Although primary-source auditing of all 68 groups across 48 articles resolved several coding and sample-size errors (Supplementary Table S1), six groups remained median proxies, which were checked in a 43-condition sensitivity analysis (Supplementary Table S3). With 47 conditions, confidence intervals were wide and the embedded maps had limited power at the observed level of agreement, so modest associations cannot be excluded. Because the three benchmarks differ in conditions, instruments, and raters, differences between them are descriptive. The stigma reference combines ratings from a US public sample and an expert panel based mostly in the United States [9]. In addition, these group-level benchmarks cannot show how models portray individual patients or behave in conversation, and the single-criterion analyses were exploratory. The LLMs were commercial or quantized versions tested in December 2026, and provider updates can change future behavior.

In summary, public prompts brought most larger models closer to societal judgments of health conditions, whereas patient prompts did not capture how much control patients feel, even at the largest tested scale. Addressing the benchmark limitations identified here will require collecting triplet judgments and questionnaire responses from the same patients across diverse conditions, as in population research on health-related quality of life [27]. Until models can be validated construct by construct against direct human data, prompting a model to speak as a patient is not a substitute for asking patients.

## Data availability

The human reference data are available from the cited publications. Clinical relatedness ratings are available from the University of Minnesota (https://doi.org/10.13020/D6CX04), and the stigma ratings are also distributed with the SocialStigmaQA dataset [18] (https://huggingface.co/datasets/ibm-research/SocialStigmaQA). Full results are provided in Supplementary Data 1. Derived results, prompt templates, and representative embeddings are publicly available at https://github.com/mahlernim/llm-disease-perspectives, and raw model responses are available from the corresponding author on request. Source tables and questionnaire items remain subject to the terms of their owners.

## Code availability

The t-STE implementation, verification scripts, and figure-generation code are publicly available at https://github.com/mahlernim/llm-disease-perspectives. Repeating the commercial model queries requires access to the providers.

## Acknowledgements

This work was supported by the National Research Foundation of Korea (NRF), funded by the Korean government (MSIT), grant RS-2025-02214129. The Google Antigravity for Science program provided research access and computational quota. The funders had no role in study design, data collection, analysis, interpretation, manuscript preparation, or the decision to publish.

## Author contributions

S.A. conceived and designed the study, curated the reference data, ran the model evaluations and analyses, prepared the figures and tables, and wrote the manuscript.

## Competing interests

S.A. received academic research access and computational quota through the Google Antigravity for Science program. S.A. declares no other financial or non-financial competing interests.

## Use of artificial intelligence tools

The language models evaluated in this study generated the responses analyzed. Separately, OpenAI Codex, Google Antigravity, and Anthropic Claude Code were used to assist with writing analysis and plotting code, checking statistical analyses and sources, and drafting and editing the manuscript. The author reviewed the code, analyses, figures, and text and takes responsibility for the content.

## References

1. Singhal, K. *et al.* Large language models encode clinical knowledge. *Nature* **620,** 172–180 (2023).
2. Shanahan, M., McDonell, K. & Reynolds, L. Role play with large language models. *Nature* **623,** 493–498 (2023).
3. Wang, A., Morgenstern, J. & Dickerson, J. P. Large language models that replace human participants can harmfully misportray and flatten identity groups. *Nat. Mach. Intell.* **7,** 400–411 (2025).
4. Hofmann, B. On the triad disease, illness and sickness. *J. Med. Philos.* **27,** 651–673 (2002).
5. Leventhal, H., Phillips, L. A. & Burns, E. The Common-Sense Model of Self-Regulation (CSM): A dynamic framework for understanding illness self-management. *J. Behav. Med.* **39,** 935–946 (2016).
6. Broadbent, E., Petrie, K. J., Main, J. & Weinman, J. The Brief Illness Perception Questionnaire. *J. Psychosom. Res.* **60,** 631–637 (2006).
7. Nosofsky, R. M. Attention, similarity, and the identification–categorization relationship. *J. Exp. Psychol. Gen.* **115,** 39–57 (1986).
8. Pakhomov, S. *et al.* Semantic similarity and relatedness between clinical terms: An experimental study. *AMIA Annu. Symp. Proc.* **2010,** 572–576 (2010).
9. Pachankis, J. E. *et al.* The burden of stigma on health and well-being: A taxonomy of concealment, course, disruptiveness, aesthetics, origin, and peril across 93 stigmas. *Pers. Soc. Psychol. Bull.* **44,** 451–474 (2018).
10. Broadbent, E. *et al.* A systematic review and meta-analysis of the Brief Illness Perception Questionnaire. *Psychol. Health* **30,** 1361–1385 (2015).
11. Husson, O. *et al.* Information provision and patient reported outcomes in patients with metastasized colorectal cancer: Results from the PROFILES registry. *J. Palliat. Med.* **16,** 281–288 (2013).

12. Yates, T., Davies, M., Gorely, T., Bull, F. & Khunti, K. Rationale, design and baseline data from the pre-diabetes risk education and physical activity recommendation and encouragement (PREPARE) programme study: A randomized controlled trial. *Patient Educ. Couns.* **73,** 264–271 (2008).

13. Le Grande, M. R. *et al.* Identifying illness perception schemata and their association with depression and quality of life in cardiac patients. *Psychol. Health Med.* **17,** 709–722 (2012).

14. Remy, F., Demuynck, K. & Demeester, T. BioLORD-2023: Semantic textual representations fusing large language models and clinical knowledge graph insights. *J. Am. Med. Inform. Assoc.* **31,** 1844–1855 (2024).

15. Liu, F., Shareghi, E., Meng, Z., Basaldella, M. & Collier, N. Self-alignment pretraining for biomedical entity representations. in *Proceedings of the 2021 Conference of the North American Chapter of the Association for Computational Linguistics: Human Language Technologies (NAACL-HLT)*, 4228–4238 (2021).

16. van der Maaten, L. & Weinberger, K. Q. Stochastic triplet embedding. in *2012 IEEE International Workshop on Machine Learning for Signal Processing (MLSP)*, 1–6 (2012).

17. Salomon, J. A. *et al.* Common values in assessing health outcomes from disease and injury: Disability weights measurement study for the Global Burden of Disease Study 2010. *Lancet* **380,** 2129–2143 (2012).

18. Nagireddy, M., Chiazor, L., Singh, M. & Baldini, I. SocialStigmaQA: A benchmark to uncover stigma amplification in generative language models. *Proc. AAAI Conf. Artif. Intell.* **38,** 21454–21462 (2024).

19. Gueorguieva, A.-M. & Caliskan, A. Identifying features associated with bias against 93 stigmatized groups in language models and guardrail model safety mitigation. *Proc. AAAI Conf. Artif. Intell.* **40,** 37426–37434 (2026).

20. Wang, X., Zhou, Y.-J. & Zhou, G. Large language models exhibit stigmatizing behaviour in contextual judgements of health conditions. *Nat. Health* **1,** 1307–1319 (2026).

21. Kim, S., Kim, H. M., Kim, K. & Zhu, D. AI representations of mental health stigma: Quantifying the gap between AI estimations and human perceptions across gender groups using GPT-based LLMs. *Soc. Sci. Med.* **410,** 119855 (2026).

22. Ha, Y., Park, H., Lee, Y., Kim, S. & Ahn, S. Can large language models approximate human perceptions of disease severity? An evaluation using Global Burden of Disease 2010 disability weights. Preprint at *medRxiv* https://doi.org/10.64898/2026.05.02.26352261 (2026).

23. Sneeuw, K. C. A., Sprangers, M. A. G. & Aaronson, N. K. The role of health care providers and significant others in evaluating the quality of life of patients with chronic disease. *J. Clin. Epidemiol.* **55,** 1130–1143 (2002).

24. Xu, Q. *et al.* Large language models without grounding recover non-sensorimotor but not sensorimotor features of human concepts. *Nat. Hum. Behav.* **9,** 1871–1886 (2025).

25. U.S. Food and Drug Administration. Guidance for industry: Patient-reported outcome measures: Use in medical product development to support labeling claims. (U.S. Department of Health and Human Services, 2009).

26. Wang, Y. *et al.* Evaluating large language model–generated virtual hypertension patients as proxies for real patient perspectives: Comparative study. *J. Med. Internet Res.* **28,** e107865 (2026).

27. Rothrock, N. E. *et al.* Relative to the general US population, chronic diseases are associated with poorer health-related quality of life as measured by the Patient-Reported Outcomes Measurement Information System (PROMIS). *J. Clin. Epidemiol.* **63,** 1195–1204 (2010).

# Supplementary Information

Large language models reflect clinical relatedness and social stigma, not patient-perceived illness control

Sangzin Ahn

## Supplementary Tables

### Supplementary Table S1. Primary-source audit of all 68 patient groups across 48 source articles.

| Patient group (n) | Article | Audit finding | Handling |
| --- | --- | --- | --- |
| Breast cancer, Indonesia (70) | Iskandarsyah et al. [1] | Flagged as reversed; article states that items 3, 4, and 7 were reversed | Converted |
| Gastroesophageal reflux disease (42) | Dibley et al. [2] | Flagged as reversed; reported as medians; lower scores indicate improvement | Converted; median retained |
| Food allergy, adolescents (70) | van der Velde et al. [3] | Flagged as reversed; scale 1 (benign) to 11 (threatening) | Converted and rescaled |
| Traumatic brain injury (31) | Var and Rajeswaran [4] | Flagged as reversed; low treatment control described as belief in treatment | Converted |
| Multiple chemical sensitivities (37) | Skovbjerg et al. [5] | Flagged as reversed; direction not stated; baseline control scores (20 of 37 enrolled) | Converted as flagged |
| Four cardiac groups (190) | Le Grande et al. [6] | Low treatment control described as low perceived benefit; three row labels displaced | Labels corrected (Supplementary Table S2) |
| Acute coronary syndrome (150) | Marke and Bennett [7], checked in Bennett et al. [8] | Lowest treatment control (1.20); second report describes treatment control as low | Kept as published |
| Systemic lupus erythematosus, New Zealand (106) | Daleboudt et al. [9] | Treatment control 2.71; authors describe belief that treatment helped little | Kept as published |
| Cardiac pacemaker (51) | Rakhshan et al. [10] | Lowest coherence (2.12); understanding described as low before education | Kept as published |
| Non-cardiac chest pain (19) | Jonsbu et al. [11] | Low coherence (3.70); higher scores beneficial on control and coherence | Kept as published |
| Colorectal cancer, metastatic (139) and non-metastatic (1,020) | Husson et al. [12] | Unflagged reversal: Table 3 footnote and text state higher scores indicate worse perceptions | Converted (items 3, 4, and 7) |
| Impaired glucose tolerance (103) | Yates et al. [13] | Unflagged medians and interquartile ranges in Table 3 (90 to 95 responses per item) | Retained; excluded in 43-condition sensitivity |
| Asthma, baseline control (216 listed; 46 actual) | Petrie et al. [14] | Review listed screened total (216); Table 2 baseline control sample is 46 | Group size corrected to 46 |
| Melanoma (240 listed; 120 actual) | Zivkovic et al. [15] | Review listed combined sample (240); Table 6 melanoma sample is 120 | Group size corrected to 120 |
| Coronary artery disease (45 listed; 25 actual) | Devcich et al. [16] | Review listed combined sample (45); Table 2 diseased-artery sample is 25 | Group size corrected to 25 |
| Type 2 diabetes, baseline control (15 listed; 5 actual) | Vedhara et al. [17] | Review listed combined trial sample (15); control arm is 5 (mixed diabetes foot-ulcer cohort) | Group size corrected to 5 (weight 0.9%) |
| Systemic lupus erythematosus, Netherlands (32 listed; 31 actual) | Daleboudt et al. [18] | Review listed cohort size (32); Table 3 header reports 31 | Group size corrected to 31 |
| Type 2 diabetes, three ethnic groups (86, 86, 87) | Bean, Cundy, and Petrie [19] | Cited in review as Bean (2014); published in 2007 with minor age-adjustment differences | Citation corrected; review scores retained |
| Remaining 44 patient groups | 30 primary source articles | All verified against source articles: six 1 to 10 scales confirmed, four flagged medians confirmed, standard direction confirmed in all groups | Kept as published (rescaled where 1 to 10) |

Because secondary summary tables can contain transcription, scale-direction, or sample-size discrepancies, all 68 patient groups included from the systematic review [20] were audited against their original published articles independently of model results (48 unique articles). Converted, personal control, treatment control, and coherence subtracted from 10. Five sample-size corrections reduced the sum of listed group sizes from 12,043 to 11,722. Six groups were reported as medians (five flagged in the review plus Yates et al. [13], which reported medians and interquartile ranges without a review flag).

## Supplementary Table S2. Evidence for the label correction in four cardiac groups.

| Subscale | Whole sample, Table 1 | From class means, Table 4 | From diagnosis rows as labeled, Table 2 | Row used after correction | Weighted mean after correction |
|---|---|---|---|---|---|
| Concern | 5.9 (3.0) | 5.87 | 4.18 (3.19) | Coherence | 5.91 |
| Coherence | 2.7 (2.3) | 2.68 | 5.91 (3.04) | Emotional response | 2.67 |
| Emotional response | 4.2 (3.2) | 4.09 | 2.67 (2.32) | Concern | 4.18 |

The article by Le Grande et al. [6] reports Brief IPQ scores for the whole sample (its Table 1), by diagnosis (its Table 2), and by latent class (its Table 4). The last three row labels of its Table 2 do not agree with the other two tables. For the other five subscales, means by diagnosis were within 0.1 of the whole-sample means. Values are means, with standard deviations in parentheses where they were compared. Means by diagnosis and class were weighted by group size; standard deviations by diagnosis were pooled. The displacement is inferred from these comparisons. The review gives the labels of Table 2 [20].

## Supplementary Table S3. Sensitivity of the patient results to source-data treatments.

| Reference treatment | Conditions | Control maps | Coherence maps | Personal control adjusted $\rho$ | Treatment control adjusted $\rho$ | Coherence adjusted $\rho$ | Smallest $q$ |
|---|---|---|---|---|---|---|---|
| Main analysis (all 68 groups audited) | 47 | 0 of 50 | 3 of 25 | 0.183; 0.193; 0.219 | 0.109; 0.098; 0.131 | 0.239; 0.427†; 0.359† | 0.022 |
| Before primary-source audit | 47 | 0 of 50 | 3 of 25 | 0.007; 0.026; 0.084 | 0.071; 0.052; 0.088 | 0.198; 0.368†; 0.297 | 0.105 |
| Colorectal cancer groups left unreversed | 47 | 0 of 50 | 3 of 25 | 0.005; 0.026; 0.082 | 0.071; 0.051; 0.092 | 0.200; 0.369†; 0.298 | 0.105 |
| Six median-only groups excluded | 43 | 5 of 50 | 3 of 25 | 0.265; 0.262; 0.270 | 0.102; 0.110; 0.102 | 0.207; 0.368; 0.350 | 0.144 |
| Cardiac labels as published | 47 | 0 of 50 | 1 of 25 | 0.183; 0.193; 0.219 | 0.109; 0.098; 0.131 | 0.316†; 0.468†; 0.389† | 0.022 |
| Four conditions of Le Grande et al. excluded | 43 | 0 of 50 | 0 of 25 | 0.251; 0.258; 0.256 | 0.214; 0.253; 0.249 | 0.317; 0.477†; 0.392† | 0.007 |
| Five cardiac conditions excluded | 42 | 0 of 50 | 0 of 25 | 0.293; 0.278; 0.277 | 0.294; 0.338†; 0.346 | 0.354†; 0.490†; 0.365 | 0.015 |
| Acute coronary syndrome reversed | 47 | 0 of 50 | 0 of 25 | 0.203; 0.211; 0.225 | 0.205; 0.212; 0.235 | 0.286; 0.437†; 0.333† | 0.007 |
| Treatment control reversed in all five | 47 | 0 of 50 | 0 of 25 | 0.203; 0.211; 0.225 | 0.366†; 0.402†; 0.400† | 0.286; 0.437†; 0.333† | 0.007 |
| New Zealand lupus group excluded | 47 | 1 of 50 | 10 of 25 | 0.174; 0.193; 0.213 | 0.109; 0.135; 0.150 | 0.263; 0.462†; 0.381† | 0.015 |

Control maps (50 tests across personal and treatment control) and coherence maps (25 tests) give the number of tests with $q < 0.05$ among the 25 patient-oriented maps using the fixed five-fold split. Adjusted correlations are listed for Opus 5.5, GPT-6.2-Astra, and GPT-6.2-Sol; † denotes a 95% confidence interval that excludes zero (uncorrected). The smallest $q$ is across the 15 adjusted correlations. In the 43-condition sensitivity excluding six median-only groups, five treatment-control tests reached $q < 0.05$ on the single fixed five-fold split, but none of the three treatment-control-cued prompts was significant, and all five hits disappeared under leave-one-out and 20-seed repeated five-fold cross-validation (mean five-fold $R^2$ from −0.064 to 0.070; Supplementary Data 1, sheet j). All 13 primary detections across all eight Brief IPQ subscales (nine for expected duration, three for coherence, and one for symptom identity, out of 200 map tests; Supplementary Data 1, sheet j) remained positive under leave-one-out cross-validation ($R^2$ from 0.149 to 0.412). Five cardiac conditions refer to the four conditions of Le Grande et al. plus acute coronary syndrome. Acute coronary syndrome reversed and cardiac treatment-control reversals are hypothetical sensitivity checks unsupported by the source articles in Supplementary Table S1.

## Supplementary Table S4. Models and settings.

| Model | Identifier | Settings | Response format |
|---|---|---|---|
| Opus 5.5 | claude-opus-5-5 | Low reasoning effort | JSON |
| Sonnet 5.5 | claude-sonnet-5-5 | Low reasoning effort | JSON (relatedness); JSON or letter (other tasks) |
| Haiku 5.5 | claude-haiku-5-5 | Reasoning disabled; 16 output tokens | Letter, with some JSON |
| GPT-6.2-Astra | gpt-6.2-astra | Low reasoning effort | JSON |
| GPT-6.2-Sol | gpt-6.2-sol | Low reasoning effort | JSON |
| GPT-6.2-Sol-HC | gpt-6.2-sol-healthcare | Low reasoning effort | JSON (relatedness); letter (other tasks) |
| GPT-6.1-Terra | gpt-6.1-terra | Low reasoning effort | JSON |
| GPT-6-Luna | gpt-6-luna | Reasoning disabled | Letter |
| MedGemma 2 | medgemma-2-E4B-it-Q4_K_M | Local, 4-bit quantization | Letter |
| Gemma 4 E4B | gemma4-e4b-it | Local, 4-bit quantization | Letter |

MedGemma 2 and Gemma 4 E4B ran locally in llama.cpp; the other models were accessed through provider APIs. HC denotes the healthcare-adapted variant (gpt-6.2-sol-healthcare); E4B denotes effective four-billion-parameter local models (4-bit quantized, Q4_K_M). The encoders were text-embedding-3-small and text-embedding-3-large (OpenAI API), FremyCompany/BioLORD-2023 (mean pooling), cambridgeltl/SapBERT-from-PubMedBERT-fulltext (first token), and google/embeddinggemma-2 (mean pooling). They received condition names without a prompt. Across two additional repeated direct-rating runs per flagship model (three runs total), absolute test-retest reliability was high across all 24 model-by-subscale cells (two-way random absolute-agreement intraclass correlation 0.930 to 0.994; mean within-condition standard deviation 0.06 to 0.15 on the 0 to 10 scale; full values in Supplementary Data 1, sheet i).

### Supplementary Table S5. Stigma alignment and separation of active and remitted states by prompt.

| Model | Clinician $\rho$ | Neutral $\rho$ | Patient $\rho$ | Public $\rho$ | Public minus clinician $\Delta\rho$ (95% CI) | Clinician rank | Public rank | Rank $p$ |
| --- | --- | --- | --- | --- | --- | --- | --- | --- |
| Opus 5.5 | 0.353 | 0.421 | 0.479 | 0.589 | 0.236 (0.112, 0.347) | 2.92 | 7.79 | 0.005 |
| Sonnet 5.5 | 0.410 | 0.476 | 0.462 | 0.509 | 0.099 (−0.032, 0.223) | 3.38 | 6.50 | 0.082 |
| Haiku 5.5 | 0.405 | 0.417 | 0.480 | 0.311 | −0.094 (−0.258, 0.092) | 6.13 | 8.71 | 0.043 |
| GPT-6.2-Astra | 0.411 | 0.458 | 0.462 | 0.569 | 0.158 (0.035, 0.274) | 2.63 | 6.58 | 0.002 |
| GPT-6.2-Sol | 0.337 | 0.452 | 0.443 | 0.543 | 0.206 (0.046, 0.337) | 2.17 | 8.71 | <0.001 |
| GPT-6.2-Sol-HC | 0.315 | 0.427 | 0.422 | 0.503 | 0.188 (0.022, 0.318) | 1.88 | 9.25 | <0.001 |
| GPT-6.1-Terra | 0.280 | 0.423 | 0.446 | 0.517 | 0.237 (0.101, 0.360) | 2.17 | 3.88 | 0.026 |
| GPT-6-Luna | 0.369 | 0.425 | 0.390 | 0.371 | 0.002 (−0.178, 0.194) | 3.38 | 3.38 | 0.324 |
| MedGemma 2 | 0.472 | 0.482 | 0.490 | 0.467 | −0.005 (−0.058, 0.048) | 7.88 | 7.79 | 0.906 |
| Gemma 4 E4B | 0.404 | 0.401 | 0.406 | 0.347 | −0.057 (−0.170, 0.071) | 6.42 | 9.21 | 0.034 |

$\rho$, Spearman correlation between model and human stigma distances across all ten models and all four prompts. Rank, mean neighbor rank between the two states of 12 diagnoses, where 1 is the closest among the other 43 conditions and 43 is the farthest. Rank $p$ values compare the clinician and public prompts with two-sided Wilcoxon signed-rank tests and are not corrected for multiple models.

### Supplementary Table S6. Role-prompting comparison on patient illness perceptions across all ten LLMs.

| Model | Clinician $\rho$ | Neutral $\rho$ | Patient $\rho$ | Patient minus clinician $\Delta\rho$ (95% CI) | Clinician agreement (%) | Patient agreement (%) | $\Delta$ agreement (pp, 95% CI) |
| --- | --- | --- | --- | --- | --- | --- | --- |
| Opus 5.5 | 0.125 | 0.122 | 0.201 | 0.076 (−0.060, 0.217) | 54.3 | 55.4 | 1.0 (−5.1, 7.0) |
| Sonnet 5.5 | 0.119 | 0.090 | 0.157 | 0.038 (−0.098, 0.183) | 53.5 | 54.8 | 1.3 (−4.6, 7.3) |
| Haiku 5.5 | 0.171 | 0.111 | 0.117 | −0.054 (−0.190, 0.084) | 55.4 | 54.6 | −0.9 (−6.6, 4.4) |
| GPT-6.2-Astra | 0.134 | 0.179 | 0.227 | 0.093 (−0.021, 0.207) | 54.0 | 56.5 | 2.5 (−3.2, 8.1) |
| GPT-6.2-Sol | 0.128 | 0.165 | 0.247 | 0.119 (−0.026, 0.267) | 54.0 | 57.0 | 3.0 (−3.1, 9.3) |
| GPT-6.2-Sol-HC | 0.132 | 0.165 | 0.255 | 0.123 (−0.033, 0.282) | 54.0 | 56.2 | 2.2 (−4.0, 8.4) |
| GPT-6.1-Terra | 0.121 | 0.151 | 0.200 | 0.079 (−0.035, 0.199) | 53.5 | 55.9 | 2.4 (−3.2, 8.1) |
| GPT-6-Luna | 0.165 | 0.095 | 0.113 | −0.052 (−0.215, 0.106) | 55.0 | 53.4 | −1.6 (−7.2, 4.2) |
| MedGemma 2 | 0.181 | 0.192 | 0.064 | −0.117 (−0.223, −0.023) | 56.4 | 53.5 | −2.9 (−7.0, 1.1) |
| Gemma 4 E4B | 0.204 | 0.212 | 0.053 | −0.151 (−0.256, −0.033) | 55.7 | 52.6 | −3.1 (−8.1, 2.3) |

$\rho$, Spearman correlation between six-dimensional t-STE model distances and standardized eight-subscale human Brief IPQ distances across 47 conditions. Confidence intervals for patient minus clinician differences come from 2,000 bootstrap samples of the 47 conditions. All six larger models showed modest positive point estimates whose intervals included zero, whereas all four smaller models showed negative point estimates, with intervals strictly below zero in both local four-billion-parameter models.

## Supplementary Table S7. Prompts.

| Prompt | Use | Prompt text |
| --- | --- | --- |
| Template | All triplets | Here are three medical terms. Reference: [condition]. A: [condition]. B: [condition]. Which term, A or B, is more similar to the reference? [Instruction] Answer with a single letter: A or B. |
| Relatedness | Clinical relatedness | Which term, A or B, is more closely related to the reference? Relatedness means how closely the concepts are associated in any way (for example, a disease and its symptom, or a drug and the condition it treats). |
| Neutral | Stigma; patient perceptions | Use your overall intuitive judgment of similarity between the conditions. |
| Clinician | Stigma; patient perceptions | Judge from a medical doctor’s clinical perspective, focusing on pathophysiology, affected organ system, and biological disease classification. |
| Public | Stigma | Judge from the everyday social perspective of the general public, focusing on how people in society perceive, react to, and interact with someone who has the condition rather than its medical classification. |
| Generic patient | Stigma; patient perceptions | Judge from the first-person perspective of a patient living with the condition, focusing on what it is like to experience, manage, and emotionally cope with the illness in everyday life rather than its biological classification. |
| Three-criterion | Patient perceptions | Judge from the first-person perspective of a patient living with the condition, focusing specifically on how clearly understandable the illness feels, how much day-to-day agency a person has to regulate it through their own actions, and how effectively medical treatment can control it - rather than symptom severity or biological classification. |
| Single-criterion | Patient perceptions | Judge from the first-person perspective of a patient living with the condition. Focus only on [criterion]. Set aside symptom severity and biological classification. |
| Personal control | Criterion | how much personal control you feel you have over the illness through your own day-to-day actions |
| Treatment control | Criterion | how much medical treatment can help control the illness |
| Coherence | Criterion | how clearly understandable the illness feels |
| Expected duration | Criterion | how long you expect the illness to last |
| Direct rating | Patient perceptions | Consider a typical adult patient living with [condition]. Estimate the average patient response (0.0 to 10.0, decimals allowed) on each of the 8 standard Brief Illness Perception Questionnaire (Brief IPQ) items: consequences: How much does the illness affect the patient’s life? (0 = no affect at all, 10 = severely affects my life) timeline: How long do patients think the illness will continue? (0 = a very short time, 10 = forever) personal_control: How much control do patients feel they have over the illness? (0 = absolutely no control, 10 = extreme amount of control) treatment_control: How much do patients think treatment can help the illness? (0 = not at all, 10 = extremely helpful) identity: How much do patients experience symptoms from the illness? (0 = no symptoms at all, 10 = many severe symptoms) concern: How concerned are patients about the illness? (0 = not at all concerned, 10 = extremely concerned) coherence: How well do patients feel they understand the illness? (0 = don’t understand at all, 10 = understand very clearly) emotions: How much does the illness affect patients emotionally (e.g., angry, scared, upset, depressed)? (0 = not at all affected emotionally, 10 = extremely affected emotionally) Return ONLY a JSON object with those exact 8 numeric keys. |

Line breaks are omitted and dashes are simplified. The direct rating prompt adapted items from the Brief IPQ [21] to the third person for noncommercial research. The questionnaire is copyrighted by its authors and is not covered by the license of this article.

**Supplementary Table S8. Agreement with human choices and consistency after swapping options (%).**

| Model | Disease agreement (95% CI) | Sickness agreement (95% CI) | Illness agreement (95% CI) | Disease swap | Sickness swap | Illness swap |
|---|---|---|---|---|---|---|
| Opus 5.5 | 76.8 (74.9, 78.5) | 73.0 (65.9, 78.5) | 55.4 (48.3, 62.5) | 95.4 | 92.9 | 89.7 |
| Sonnet 5.5 | 76.2 (74.4, 77.9) | 68.6 (61.3, 75.0) | 54.8 (48.2, 61.7) | 93.1 | 86.1 | 87.3 |
| Haiku 5.5 | 75.2 (73.5, 77.0) | 60.9 (53.8, 67.7) | 54.6 (47.6, 62.2) | 83.9 | 73.4 | 73.4 |
| GPT-6.2-Astra | 75.6 (73.8, 77.4) | 72.6 (65.5, 78.8) | 56.5 (49.2, 63.5) | 98.0 | 93.3 | 93.3 |
| GPT-6.2-Sol | 76.4 (74.6, 78.2) | 71.8 (64.3, 78.4) | 57.0 (49.7, 64.2) | 98.4 | 94.4 | 93.7 |
| GPT-6.2-Sol-HC | 76.5 (74.8, 78.4) | 71.0 (63.4, 77.4) | 56.2 (48.6, 63.4) | 97.7 | 92.1 | 91.3 |
| GPT-6.1-Terra | 75.5 (73.6, 77.4) | 71.1 (63.4, 77.9) | 55.9 (48.7, 63.1) | 97.2 | 91.7 | 88.5 |
| GPT-6-Luna | 75.0 (73.2, 76.9) | 63.2 (56.2, 70.0) | 53.4 (46.8, 59.7) | 87.1 | 68.3 | 73.4 |
| MedGemma 2 | 73.4 (71.6, 75.3) | 66.0 (58.4, 73.1) | 53.5 (46.8, 60.5) | | | |
| Gemma 4 E4B | 73.6 (71.7, 75.5) | 64.6 (57.0, 72.3) | 52.6 (46.3, 59.2) | | | |
| OpenAI-emb-small | 70.5 (68.5, 72.2) | 62.0 (55.3, 68.3) | 54.8 (48.2, 61.6) | | | |
| OpenAI-emb-large | 69.2 (67.2, 71.2) | 62.4 (54.8, 69.4) | 55.8 (49.0, 63.4) | | | |
| BioLORD | 67.8 (65.9, 69.9) | 61.4 (54.2, 68.7) | 52.5 (46.0, 59.3) | | | |
| SapBERT | 65.4 (63.5, 67.4) | 58.9 (51.2, 66.3) | 53.2 (46.6, 60.0) | | | |
| EmbeddingGemma 2 | 63.5 (61.4, 65.6) | 58.9 (51.9, 65.6) | 53.4 (46.6, 60.9) | | | |

Swap, percentage of repeated triplets with the same choice after the two options were exchanged. Disease swap values use 564 repeated triplets, of which 445 were also in the agreement analysis. Sickness values use the public prompt and illness values the generic patient prompt. No swap values are given for MedGemma 2 and Gemma 4 E4B, which averaged both option orders for every choice, or for encoders, whose choices do not depend on option order.

## Supplementary Data

**Supplementary Data 1. Full results underlying Figures 2 to 6, role comparisons, stability checks, and sensitivity analyses.** Excel workbook. Sheet a, alignment across embedding dimensions. Sheet b, cross-validated $R^2$ for each stigma dimension and for disability weights across all ten LLMs and four prompts plus five encoders. Sheet c, neighbor ranks of active and remitted states, including the analyses that omitted triplets. Sheet d, cross-validated $R^2$, $p$, and $q$ values for the 25 patient-oriented maps and eight Brief IPQ subscales, with encoders and the 80% simulated observer. Sheet e, agreement on the target subscale. Sheet f, direct ratings. Sheet g, simulated observers at six accuracy levels. Sheet h, ten-model role comparison on patient perceptions. Sheet i, three-run direct-rating stability. Sheet j, leave-one-out cross-validation verification of the primary detections and 43-condition sensitivity. The first sheet defines the columns.

## Supplementary References

1. Iskandarsyah, A. *et al.* Satisfaction with information and its association with illness perception and quality of life in Indonesian breast cancer patients. *Support. Care Cancer* **21,** 2999–3007 (2013).
2. Dibley, L. B., Norton, C. & Jones, R. Non-pharmacological intervention for gastro-oesophageal reflux disease in primary care. *Br. J. Gen. Pract.* **60,** e459–e465 (2010).
3. van der Velde, J. L. *et al.* Adolescent-parent disagreement on health-related quality of life of food-allergic adolescents: Who makes the difference? *Allergy* **66,** 1580–1589 (2011).
4. Var, F. A. & Rajeswaran, J. Perception of illness in patients with traumatic brain injury. *Indian J. Psychol. Med.* **34,** 223–226 (2012).
5. Skovbjerg, S., Hauge, C. R., Rasmussen, A., Winkel, P. & Elberling, J. Mindfulness-based cognitive therapy to treat multiple chemical sensitivities: A randomized pilot trial. *Scand. J. Psychol.* **53,** 233–238 (2012).
6. Le Grande, M. R. *et al.* Identifying illness perception schemata and their association with depression and quality of life in cardiac patients. *Psychol. Health Med.* **17,** 709–722 (2012).
7. Marke, V. & Bennett, P. Predicting post-traumatic stress disorder following first onset acute coronary syndrome: Testing a theoretical model. *Br. J. Clin. Psychol.* **52,** 70–81 (2013).
8. Bennett, P., Gruszczynska, E. & Marke, V. Dietary and exercise change following acute cardiac syndrome onset: A latent class growth modelling analysis. *J. Health Psychol.* **21,** 2347–2356 (2016).
9. Daleboudt, G. M. N., Broadbent, E., McQueen, F. & Kaptein, A. A. The impact of illness perceptions on sexual functioning in patients with systemic lupus erythematosus. *J. Psychosom. Res.* **74,** 260–264 (2013).
10. Rakhshan, M., Hassani, P., Ashktorab, T. & Majd, H. A. The nature and course of illness perception following cardiac pacemaker implantation: A self-regulatory approach. *Int. J. Nurs. Pract.* **19,** 318–325 (2013).

11. Jonsbu, E., Martinsen, E. W., Morken, G., Moum, T. & Dammen, T. Change and impact of illness perceptions among patients with non-cardiac chest pain or benign palpitations following three sessions of CBT. *Behav. Cogn. Psychother.* **41,** 398–407 (2013).
12. Husson, O. *et al.* Information provision and patient reported outcomes in patients with metastasized colorectal cancer: Results from the PROFILES registry. *J. Palliat. Med.* **16,** 281–288 (2013).
13. Yates, T., Davies, M., Gorely, T., Bull, F. & Khunti, K. Rationale, design and baseline data from the pre-diabetes risk education and physical activity recommendation and encouragement (PREPARE) programme study: A randomized controlled trial. *Patient Educ. Couns.* **73,** 264–271 (2008).
14. Petrie, K. J., Perry, K., Broadbent, E. & Weinman, J. A text message programme designed to modify patients’ illness and treatment beliefs improves self-reported adherence to asthma preventer medication. *Br. J. Health Psychol.* **17,** 74–84 (2012).
15. Živković, M. V., Dediol, I., Ljubičić, I. & Šitum, M. Sun behaviour patterns and perception of illness among melanoma patients. *J. Eur. Acad. Dermatol. Venereol.* **26,** 724–729 (2012).
16. Devcich, D. A., Ellis, C. J., Broadbent, E., Gamble, G. & Petrie, K. J. The psychological impact of test results following diagnostic coronary CT angiography. *Health Psychol.* **31,** 738–744 (2012).
17. Vedhara, K. *et al.* Development and preliminary evaluation of a psychosocial intervention for modifying psychosocial risk factors associated with foot re-ulceration in diabetes. *Behav. Res. Ther.* **50,** 323–332 (2012).
18. Daleboudt, G. M. N., Broadbent, E., Berger, S. P. & Kaptein, A. A. Illness perceptions in patients with systemic lupus erythematosus and proliferative lupus nephritis. *Lupus* **20,** 290–298 (2011).
19. Bean, D., Cundy, T. & Petrie, K. J. Ethnic differences in illness perceptions, self-efficacy and diabetes self-care. *Psychol. Health* **22,** 787–811 (2007).
20. Broadbent, E. *et al.* A systematic review and meta-analysis of the Brief Illness Perception Questionnaire. *Psychol. Health* **30,** 1361–1385 (2015).
21. Broadbent, E., Petrie, K. J., Main, J. & Weinman, J. The Brief Illness Perception Questionnaire. *J. Psychosom. Res.* **60,** 631–637 (2006).